\documentclass[sigconf]{acmart}

\usepackage[T1]{fontenc}
\usepackage{graphicx}
\usepackage{algorithmic}
\usepackage{graphicx}
\usepackage{hyperref}
\usepackage{todonotes}
\usepackage{xcolor}
\usepackage{yfonts}
\usepackage{amsmath}
\usepackage{mathtools}
\usepackage[T1]{fontenc}
\usepackage{stmaryrd}
\usepackage{textcomp}
\usepackage{multirow}
\usepackage{tikz}
\usepackage{booktabs}
\usepackage[table]{xcolor}
\usepackage{footmisc}

\usepackage{changes}
\definechangesauthor[name=nicolas, color=red]{nr}
\definechangesauthor[name=pierre, color=green]{pim}
\definechangesauthor[name=catherine, color=blue]{cf}

\definecolor{lightgray}{gray}{0.8}

\AtBeginDocument{
  }

\setcopyright{acmlicensed}

\copyrightyear{2027}
\acmYear{2027}
\setcopyright{cc}
\setcctype{by}
\acmConference[SAC '27]{The 42nd ACM/SIGAPP Symposium on Applied Computing}{April 05--09, 2027}{Gwangju, Republic of Korea}
\acmBooktitle{The 42nd ACM/SIGAPP Symposium on Applied Computing (SAC '27), April 05--09, 2027, Gwangju, Republic of Korea}
\acmDOI{10.1145/3863959.3873228}
\acmISBN{979-8-4007-3136-5/2027/04}

\begin{document}

\title{When Negative Triples Aren’t Completely False: \\A Schema Injection Approach for Link Prediction}
\renewcommand{\shorttitle}{When Negative Triples Aren’t Completely False}

\author{Nicolas Robert}
\orcid{0009-0009-2595-6168}
\authornotemark[1]
\affiliation{
  \institution{\href{https://univ-cotedazur.fr}{Université Côte d'Azur}, \href{https://www.inria.fr}{Inria}, \href{https://www.cnrs.fr}{CNRS}, \href{https://www.i3s.unice.fr}{I3S}}
  \city{Sophia-Antipolis}
  \country{France}
}
\email{nicolas.robert@inria.fr}

\author{Pierre Monnin}
\orcid{0000-0002-2017-8426}
\affiliation{
  \institution{\href{https://univ-cotedazur.fr}{Université Côte d'Azur}, \href{https://www.inria.fr}{Inria}, \href{https://www.cnrs.fr}{CNRS}, \href{https://www.i3s.unice.fr}{I3S}}
  \city{Sophia-Antipolis}
  \country{France}
}
\email{pierre.monnin@inria.fr}

\author{Catherine Faron}
\orcid{0000-0001-5959-5561}
\affiliation{
  \institution{\href{https://univ-cotedazur.fr}{Université Côte d'Azur}, \href{https://www.inria.fr}{Inria}, \href{https://www.cnrs.fr}{CNRS}, \href{https://www.i3s.unice.fr}{I3S}}
  \city{Sophia-Antipolis}
  \country{France}
}
\email{catherine.faron@inria.fr}

\renewcommand{\shortauthors}{N. Robert et al.}

\begin{abstract}
Due to their semi-automatic construction process, Knowledge Gr\-aphs (KGs) inherently suffer from incompleteness. 
To tackle this issue, several approaches of link prediction have been proposed, the most promising of which are based on knowledge graph embedding models. 
However, the latter often disregard KG schemas, albeit containing relevant knowledge such as domain and range of relations. 
Recent approaches inject schema axioms into loss functions during training, but these are loss-specific.
In this work, we introduce a new generic approach of schema injection in loss functions based on a share of truth granted to negative triples that are coherent with the schema. 
Compared with related work on realistic scenarios with incomplete schema (\textit{e.g.,} no domain or range for some relations), our proposal showcases significant improvements on both rank-based and semantic-based metrics. 
\end{abstract}



\maketitle

\section{Introduction}
A \emph{Knowledge Graph (KG)} can be defined as a set of triples $(h, r, t)$ where each triple denotes that a \emph{head} entity $h$ has a \emph{relation} $r$ with a \emph{tail} entity $t$.
KGs usually rely on a \emph{schema} that can contain declarations of hierarchies of classes (also called types) and relations, and relation signatures. A relation signature is a pair of classes called domain and range, which provide the types of the heads or tails of triples using the relation.
KGs are inherently incomplete, due to their manual or semi-automatic construction approaches~\cite{2021Hogan}. 
Several tasks tackle this issue, such as \emph{knowledge extraction}, which aims at extracting triples from text, or \emph{Link Prediction} (LP), which is the focus of this paper.

Given an incomplete triple $(h, r, ?)$ or $(?, r, t)$, LP consists in predicting the missing tail or the missing head, respectively. 
Several settings and approaches have been proposed for LP~\cite{2021Hogan,dAmatoMMS23,abs-2312-04997}, including \emph{Knowledge Gr\-aph Embedding Models (KGEMs)} which have been extensively studied~\cite{JiPCMY22}.
These models learn a vector-based representation of entities and relations, that are used to compute a plausibility score for triples $(h, r, t)$.
Learning embeddings is often treated as a supervised machine learning task, hence requiring a loss function and both positive and negative triples.
Since KGs only contain positive knowledge, there is a need to generate ``negative'' triples. 
The generation of these negative triples is referred to as \emph{negative sampling} and is often performed by corrupting positive triples. 
Such a corruption may lead to generating negative triples that are coherent w.r.t. the domain and range of their relation, \textit{e.g.}, $(\text{Paris}, \text{capitalOf}, \text{Italy})$, and negative triples that are incoherent, \textit{e.g.}, $(\text{Paris}, \text{capitalOf}, \text{BarackObama})$~\cite{HubertMBM24}.

Early KGEM approaches disregarded the schemas that KGs can include. 
However, recently, more and more works study their impact, \textit{e.g.}, \cite{MonninRNC22,IanaP20} by saturating the KG with inferences before training, \cite{HubertMBM23} proposing new metrics to measure the semantics captured by models, or \cite{dAmatoQF21,HubertMBM24} injecting knowledge in loss functions. 
In particular, \cite{HubertMBM24} proposed schema injection approaches for commonly adopted loss functions in LP, treating differently each negative triple depending on its coherence with domain and range of relations. 
Experiments on a wide array of KGEMs showed promising results, with improvements both in terms of schema capture and rank performance (\textit{i.e.}, respectively, predicting schema-coherent triples and predicting the expected positive triples).
However, those approaches are specific to the formula of each loss function, making their extension to other loss functions not straightforward.
Besides, they were only tested on datasets with a complete schema, \textit{i.e.} with all entities typed, and all relations domains and ranges defined. 
Recent work investigated these injection approaches on realistic datasets with incomplete schemas, with more nuanced outcomes. 
Indeed, even though the schema capture performance of models was improved, their rank-based performance was decreased compared to a standard training~\cite{RobertMF26}. 
These limitations motivated us to investigate the following research questions:
\begin{description}
    \item[RQ1.] How can schema information be generally injected into different loss functions?
    \item[RQ2.] To what extent does a general schema injection affect KGEM performance when the available schema is incomplete?
    \item[RQ3.] Which types of triples derive the greatest benefit from a general schema injection under an incomplete schema?
\end{description}

To address these questions, we propose a generic approach to perform schema injection in any loss functions. 
Precisely, we compute a convex combination of two loss values, one considering the schema-coherent negative triples as positives and one considering them as negatives, weighted by a new hyperparameter that we call \textit{share of truth}. 
We applied our generic approach to derive several \emph{schema-driven} loss functions from standard ones, and combined them with state of the art KGEMs for evaluation on widely accepted LP datasets with an incomplete schema.
Our results showcase global improvements in both rank and semantic-based performance metrics, even for triples without schema information. 
These results confirm that injecting schemas, even incomplete, in neuro-symbolic approaches for link prediction is paramount to increasing their performance and semantic coherence.

The remainder of this article is organized as follows.
Section~\ref{sec:related-work} summarizes the related work. 
Section~\ref{sec:new-implementation} presents our generic approach to perform schema injection into loss functions. 
Section~\ref{sec:experiments} presents the experiments to evaluate our approach. Section~\ref{sec:discussion} discusses our results, and Section~\ref{sec:conclusion} concludes.

\section{Related Work}\label{sec:related-work}

\subsection{Families of KGEMs}\label{sec:families-of-kgems}

This work focuses on KGEMs for the LP task. Therefore, only KGEM-based LP models are described hereafter. 
There exist different families of models, stemming from the different computations for the plausibility score of a triple, given the embeddings of entities and relations.

\paragraph{Geometric models.}\label{sec:translational-distance}
These models use a distance function in the scoring function and consider the embedding of the relation as a geometric transformation applied on the head entity to obtain the tail entity. 
\emph{TransE}~\cite{BordesUGWY13} is the earliest model of this family and considers relations as translations. 
Given a triple $(h, r, t)$, the vector representations of the head $e_{h}$, relation $e_{r}$, and tail $e_{t}$ are learned such that $e_{h}+e_{r}\approx e_{t}$. 
TransE was then extended with \emph{TransH}~\cite{WangZFC14} where relations are translations in relation-specific hyperplanes in which $e_{h}$ and $e_{t}$ are projected.
Other models adopt alternative geometric transformations, such as rotation for RotatE~\cite{SunDNT19}, or other coordinate systems such as polar coordinates for HAKE~\cite{ZhangCZW20}.

\paragraph{Semantic matching models.}\label{sec:semantic-matching} These models use an inner product in the scoring function. 
To illustrate, \emph{DistMult}~\cite{YangYHGD14a} is a bilinear diagonal model that uses a trilinear dot product as its scoring function: $\langle e_{h},W_{r},e_{t}\rangle$.
It is similar to \emph{RESCAL}~\cite{NickelTK11} except relation matrices $W_{r}$ are all diagonal. 
Models can also use different representation spaces, such as \cite{TrouillonWRGB16} \emph{ComplEx} that relies on complex-valued vectors to represent entities and relations, \textit{i.e.}, $e_{h},e_{r},e_{t}\in\mathbb{C}^d$. Alternatively, models can build upon higher-order representations than vectors and matrices, such as \emph{TuckER}~\cite{BalazevicAH19} that utilizes tensor factorization to compute the score of a triple as the product between a three-mode core tensor $\textswab{W}$, the head embedding $e_{h}$, the relation embedding $e_{r}$, and the tail embedding $e_{t}$.

\paragraph{Neural network-based models.}\label{sec:neural network-based}
These models rely on layers of artificial neural networks to compute triple plausibility scores.
Hence, the transformations and computations applied on embeddings are also learned during training.
For example, \cite{DettmersMS018} \emph{ConvE} concatenates the triple head and relation embeddings $e_{h}$ and $e_{r}$ into a 2D matrix $[e_{h}; e_{r}]$ on which 2D convolutions are performed. \cite{SchlichtkrullKB18} extend in \emph{R-GCN} the idea of applying graph convolutional networks~\cite{DuvenaudMABHAA15,KipfW17} to multi-relational data, \textit{i.e.}, knowledge graphs. 
In an R-GCN layer $(l)$, the embedding of an entity is computed by aggregating its own embedding at layer $(l-1)$ and a graph convolution of the embeddings at layer $(l-1)$ of its neighbors in the graph. 

\subsection{Families of Loss Functions for LP}\label{sec:families-of-loss}

As aforementioned, the training of KGEMs is based on both positive and negative triples grouped in a batch $\mathcal{B}$.
These triples are used in loss functions that drive models to assign high scores to positive triples, and low scores to negative ones. There are three main families of loss functions, according to their structure.

\emph{Pointwise} loss functions consider each triple $t$ separately and compare its score $s(t)$ assigned by the model with its ground truth $l(t)$ (\textit{i.e.}, $l^+$ if positive, $l^-$ otherwise).
The two main pointwise functions used for LP are the \emph{Pointwise Logistic Loss (PLL)} and the \emph{Binary Cross Entropy Loss (BCEL)}, defined respectively in Equation~\eqref{eq:pll} and Equation~\eqref{eq:bcel}.
\begin{equation}\label{eq:pll}
    \mathcal{L}_{\text{PLL}}=\frac{1}{\lvert \mathcal{B}\rvert}\sum_{t\in \mathcal{B}}{\log(1+e^{-l(t)\cdot s(t)})} \text{ with } l^+ = 1 \text{ and } l^- = -1
\end{equation}
\begin{multline}\label{eq:bcel}
    \mathcal{L}_{\text{BCEL}}=\frac{1}{\lvert \mathcal{B}\rvert}\sum_{t\in \mathcal{B}}{l(t)\:\log(s(t))+(1-l(t))\:\log(1-s(t))} \\
    \text{ with } l^+ = 1 \text{ and } l^- = 0
\end{multline}

\emph{Pairwise} loss functions compare scores of positive triples $t^{+}$ with scores of negative triples $t^{-}$, to maximize the difference between them. 
The main pairwise function used for LP is the \emph{Pairwise Hinge Loss (PHL)}, defined in Equation~\eqref{eq:phl}.
\begin{equation}\label{eq:phl}
    \mathcal{L}_{\text{PHL}}=\frac{1}{\lvert \mathcal{B}\rvert}\sum_{(t^{+},t^{-})\in \mathcal{B}}{\max(0, \gamma+s(t^{-})-s(t^{+}))}
\end{equation}

\emph{Setwise} loss functions compare more than two triple scores. 
Such setwise operations can for instance decrease the weight of trivial negative samples~\cite{SunDNT19} or normalize the scores of a batch of triples into a probability distribution~\cite{KadlecBK17,RuffinelliBG20}.

In our experiments (Section~\ref{sec:experiments}), we restrict ourselves to the subset of KGEMs and their losses that are summarized in Table~\ref{tab:selected-kgems}, to ensure comparison with baseline work introduced below.

\begin{table}
    \caption{KGEMs and their original loss functions.}
    \centering
    \label{tab:selected-kgems}
    \resizebox{\linewidth}{!}{
        \begin{tabular}{llll} 
            \toprule
            \multicolumn{1}{l}{Family} & \multicolumn{1}{l}{KGEM} & \multicolumn{1}{l}{Scoring function} & \multicolumn{1}{l}{Loss} \\
            \midrule
            \multirow{2}*{Geometric models} & TransE & $-d(e_{h}+e_{r}-e_{t})$ & $\mathcal{L}_{PHL}$ \\ 
            & TransH & $-d(e_{h_{\bot}}+d_{r}-e_{t_{\bot}})$ & $\mathcal{L}_{PHL}$ \\  
            \midrule
            \multirow{2}*{Semantic matching models} & DistMult & $\langle e_{h},W_{r},e_{t}\rangle$ & $\mathcal{L}_{PHL}$ \\
            & ComplEx & $Re(e_{h}\odot e_{r}\odot \overline{e}_{t})$ & $\mathcal{L}_{PLL}$ \\
            & TuckER & $\textswab{W}\times_{1}e_{h}\times_{2}e_{r}\times_{3}e_{t}$ & $\mathcal{L}_{BCEL}$ \\
            \midrule
            \multirow{1}*{Neural network-based models} & ConvE & $g(vec(g([\widehat{e}_{h}; \widehat{e}_{r}])*\omega) W)\cdot e_{t}$ & $\mathcal{L}_{BCEL}$ \\
            \bottomrule
        \end{tabular}
    }
\end{table}

\subsection{Schema Injection into Loss Functions}\label{sec:symbolic-knowldege-injection}

Existing work already investigated the injection of schema axioms in loss functions to improve LP performance of KGEMs.
For example,~\cite{MinerviniCMNV17} focus on equivalent and inverse relations that they represent as soft constraints in loss functions. 
\cite{dAmatoQF21} consider a wider range of axioms via additional terms in loss functions, both on relations (inverse, equivalence) and classes (subsumption, equivalence).
\cite{HubertMBM24} perform schema injection through the introduction of a \emph{semantic factor} $\epsilon \in~]0; 1[$ in loss computation to treat differently schema-coherent negative triples from schema-incoherent ones. 
Note that none of the aforementioned approaches propose a truly generic framework that can be extended to all losses and all schema axioms. 

In particular, in~\cite{HubertMBM24}, the schema-driven versions of $\mathcal{L}_{PHL}$, $\mathcal{L}_{BCEL}$ and $\mathcal{L}_{PLL}$ are defined separately and differently, without a general scheme to be extended to other loss functions, such as those from the setwise family. 
The schema-driven PHL function applies a margin of $\gamma\cdot\epsilon$, instead of $\gamma$, between positive and schema-coherent negative triples. 
The schema-driven BCEL function uses $\epsilon$ as the label value for the schema-coherent negative triples. 
Finally, the schema-driven PLL function uses $\epsilon$ as a probability, at each batch loss computation, of considering the schema-coherent negative triples as positive.
This motivated our present work, aiming for a generic method that is applicable to any loss functions, considering the approach of Hubert et al. as a baseline.

\subsection{Soft Labelling for Classification}\label{sec:soft-labels}

Our approach is also related to soft labeling, which consists in assigning intermediate values to samples between the positive and negative labels in a classification task, primarily to account for label uncertainty~\cite{VriesT25}. Our proposal adopts a similar perspective by differentiating the way semantically coherent negatives are considered during training. Under the Open World Assumption adopted by knowledge graphs, such semantically coherent negatives may correspond either to true negatives or to unknown positives. Our approach can be seen as explicitly accounting for the uncertainty associated with their truthfulness by assigning them a distinct role in the training process.
While both soft labeling and our approach extend the binary true/false setting by considering additional label values, and may yield equivalent formulations for some of the loss functions we consider, they are not generally interchangeable. The two approaches address different types of uncertainty and serve different purposes: soft labeling models uncertainty in the target label, whereas our approach distinguishes semantically coherent negatives based on their uncertain truth status. Moreover, soft labeling is not applicable to all loss functions, notably those belonging to the pairwise family.

\section{Generic Schema Injection in Loss Functions}\label{sec:new-implementation}

\subsection{Overview}\label{sec:overview}

We propose a general approach for schema injection into loss functions focused on schema-coherent negative triples in the computation of the loss values.
Our rationale is that schema-coherent negative triples should be considered with a proportion of positivity.
Hence, our proposition consists in a convex combination of two loss values: one with schema-coherent negative triples considered as positives, and another one with those considered negatives. The combination weight is referred to as the \emph{share of truth} $p^{\approx} \in\ ]0; 1[$ of schema-coherent negative triples.

Formally, let a batch $\mathcal{B}$ of triples be partitioned into a subset of positive triples $\mathcal{B}^+$ and a subset of negative triples $\mathcal{B}^-$. 
Let $\mathcal{B}^{\perp}$ be the subset of $\mathcal{B}^-$ of schema-incoherent negative triples, and $\mathcal{B}^{\approx}$ be the subset of 
schema-coherent negative triples. 
In our proposed framework, we consider the two cases: (i) $\mathcal{B}^{\approx}\subset\mathcal{B}^{+}$ where the schema-coherent negative triples are considered positives, and (ii) $\mathcal{B}^{\approx}\subset\mathcal{B}^{-}$ where they are considered negatives. 
We thus define the schema injection in the batch loss value $\mathcal{L(\mathcal{B})}$ as in Equation~\eqref{eq:general-injection}:
\begin{equation}\label{eq:general-injection}
    \mathcal{L}^s\left(\mathcal{B}\right) = p^{\approx}\cdot\mathcal{L}\left(\mathcal{B}~|~\mathcal{B}^{\approx}\subset\mathcal{B}^{+}\right) + \left(1-p^{\approx}\right)\cdot\mathcal{L}\left(\mathcal{B}~|~\mathcal{B}^{\approx}\subset\mathcal{B}^{-}\right)
\end{equation}

When $p^{\approx}=0$, the model is trained for LP without schema injection. Conversely, when $p^{\approx}=1$, semantically coherent negative triples are treated exclusively as positive triples during training. This can be interpreted as training the model to predict the schema coherence of a triple rather than its truthfulness. More generally, $p^{\approx}$ controls the extent to which schema coherence contributes to the training objective and can therefore be viewed as a weight assigned to learning the schema. We treat $p^{\approx}$ as a hyperparameter, as its optimal value may depend on both the model architecture and the characteristics of the dataset, such as the number of known classes or the availability of relation signatures.

We hypothesize that assigning a degree of positivity to schema-coherent negative triples can improve link prediction performance. Recall that negative triples are generated through negative sampling. While schema-incoherent negatives are likely to correspond to true negatives, schema-coherent negatives may correspond either to true negatives or to unknown positives under the Open World Assumption. Treating these two types of negatives identically may therefore penalize triples that are plausible but merely unobserved in the KG. By assigning greater importance to schema coherence during training, our approach can increase the scores of such schema-coherent triples, potentially improving the overall performance of KGEMs.

We develop on how to apply Equation~\eqref{eq:general-injection} to the pointwise loss functions in Section~\ref{sec:new-pointwise}, and to the pairwise loss functions in Section~\ref{sec:new-pairwise}. 

\subsection{Schema-Driven Pointwise Loss Functions}\label{sec:new-pointwise}

\paragraph{Reformulation of the standard pointwise loss functions.} 
Let $f:\mathbb{R}\times\mathbb{R}~\mapsto~\mathbb{R}$ be a standard pointwise error function mapping a predicted score $s(t)$ and label $l(t)$ of a triple $t$ to the related error value $f(s(t), l(t))$. The batch loss value $\mathcal{L}(\mathcal{B})$ is then the average of the error values of all the triples of that batch. 
We define the \emph{positive pointwise error function} $f^+(s(t))=f(s(t), l^+)$ as the function $f$ applied on a triple considered positive, and the \emph{negative pointwise error function} $f^-(s(t))=f(s(t), l^-)$ as the function $f$ applied on a triple considered negative. 
In standard loss functions, where $\mathcal{B}^{\approx}$ is considered as a subset of $\mathcal{B}^-$, the batch loss value $\mathcal{L}(\mathcal{B})$ using function $f$ can be decomposed as in Equation~\eqref{eq:loss-pointwise}:
\begin{multline}\label{eq:loss-pointwise}
\mathcal{L}\left(\mathcal{B}\right) = \frac{1}{|\mathcal{B}|}\sum_{t\in\mathcal{B}}f\left(s\left(t\right),l\left(t\right)\right) \\
\shoveleft{=\frac{1}{|\mathcal{B}|}\left[\sum_{t^+\in\mathcal{B}^+}f^+\left(s\left(t^+\right)\right)+\sum_{t^{-}\in\mathcal{B}^{-}}f^{-}\left(s\left(t^{-}\right)\right)\right]} \\
\shoveleft{=\frac{1}{|\mathcal{B}|}\sum_{t^+\in\mathcal{B}^+}f^+\left(s\left(t^+\right)\right)+\frac{1}{|\mathcal{B}|}\sum_{t^{\approx}\in\mathcal{B}^{\approx}}f^{-}\left(s\left(t^{\approx}\right)\right)+} \\
\frac{1}{|\mathcal{B}|}\sum_{t^{\perp}\in\mathcal{B}^{\perp}}f^{-}\left(s\left(t^{\perp}\right)\right)
\end{multline}

\paragraph{Formulation of the schema-driven pointwise loss functions.} In the standard implementation, since $\mathcal{B}^{\approx}$ is a subset of $\mathcal{B}^-$, the negative error function $f^-$ is applied on the schema-coherent negative triples. 
In our approach of schema-driven loss functions, we also consider the case where $\mathcal{B}^{\approx}$ is a subset of $\mathcal{B}^+$, in which case it is the positive error function $f^+$ that must be applied on the schema-coherent triples. 
Accordingly, the schema-driven pointwise loss function is a weighted sum of these two cases, as defined in Equation~\eqref{eq:pointwise-v2}.

\begin{multline}\label{eq:pointwise-v2}
    \mathcal{L}^s\left(\mathcal{B}\right)=\frac{1}{|\mathcal{B}|}\sum_{t^+\in\mathcal{B}^+}f^+\left(s\left(t^+\right)\right)+ \frac{1}{|\mathcal{B}|}\sum_{t^{\approx}\in\mathcal{B}^{\approx}}f_p^{\approx}\left(s\left(t^{\approx}\right)\right)+ \\
    \frac{1}{|\mathcal{B}|}\sum_{t^{\perp}\in\mathcal{B}^{\perp}}f^{-}\left(s\left(t^{\perp}\right)\right)
\end{multline}
\noindent with $f_p^{\approx}$ the so-called \emph{coherence pointwise error function}, that is a convex combination of $f^+$ and $f^-$ as defined in Equation~\eqref{eq:f-approx-p}:
\begin{equation}\label{eq:f-approx-p}
    f_p^{\approx}\left(s\left(t\right)\right)=p^{\approx} f^+\left(s\left(t\right)\right)+\left(1-p^{\approx}\right)f^-\left(s\left(t\right)\right) 
\end{equation}
\noindent with $p^{\approx}$ a hyperparameter that we call the \textit{share of truth} for schema-coherent negative triples.

Note that, when applied to $\mathcal{L}_{\text{BCEL}}$, our generic schema injection approach gives an equivalent formulation to the one proposed in~\cite{HubertMBM24}, and when applied to $\mathcal{L}_{\text{PLL}}$, gives a formulation that corresponds to the expected value of the one proposed in~\cite{HubertMBM24}, thus increasing the soundness of the training process under $\mathcal{L}_{\text{PLL}}$. 

\subsection{Schema-Driven Pairwise Loss Functions}\label{sec:new-pairwise}

\paragraph{Reformulation of the standard pairwise loss functions.} 
Let $f:\mathbb{R}\times\mathbb{R}~\mapsto~\mathbb{R}$ be a standard pairwise error function  mapping the pair of  scores $s(t^+)$ and $s(t^-)$ of a positive and a negative triple to their related error value. 
In the standard loss functions, where $\mathcal{B}^{\approx}$ is considered as a subset of $\mathcal{B}^-$, the loss value of the batch $\mathcal{B}$ using the pairwise loss function $f$ can be decomposed as in Equation~\eqref{eq:loss-pairwise}: 
\begin{multline}\label{eq:loss-pairwise}
    \mathcal{L}\left(\mathcal{B}\right)=\frac{1}{|\mathcal{B}|}\sum_{t^+\in\mathcal{B}^+}\sum_{t^-\in\mathcal{B}^-}f\left(s\left(t^+\right),s\left(t^-\right)\right) \\
    \shoveleft{= \frac{1}{|\mathcal{B}|}\sum_{t^+\in\mathcal{B}^+}\sum_{t^{\perp}\in\mathcal{B}^{\perp}}f\left(s\left(t^+\right),s\left(t^{\perp}\right)\right)+} \\
    \frac{1}{|\mathcal{B}|}\sum_{t^+\in\mathcal{B}^+}\sum_{t^{\approx}\in\mathcal{B}^{\approx}}f\left(s\left(t^+\right),s\left(t^{\approx}\right)\right)
\end{multline}

\paragraph{Formulation of the schema-driven pairwise loss functions.} 

In the standard implementation, since $\mathcal{B}^{\approx}$ is a subset of $\mathcal{B}^-$, the pairwise error is applied between the positive and schema-incoherent negative triples and between the positive and schema-coherent negative triples. 
In our approach of schema-driven loss functions, we also consider the case where $\mathcal{B}^{\approx}$ is a subset of $\mathcal{B}^+$, in which case the pairwise error must be applied between the positive and schema-incoherent negative triples and between the schema-coherent and schema-incoherent negative triples. 
Accordingly, the schema-driven pairwise loss function is a weighted sum of these two cases, as defined in Equation~\eqref{eq:pairwise-v2}:
\begin{multline}\label{eq:pairwise-v2}
     \mathcal{L}^s\left(\mathcal{B}\right)=\frac{1}{|\mathcal{B}|}\sum_{t^+\in\mathcal{B}^+}\sum_{t^{\perp}\in\mathcal{B}^{\perp}}f\left(s\left(t^+\right),s\left(t^{\perp}\right)\right) \\
     + \frac{p^{\approx}}{|\mathcal{B}|}\sum_{t^{\approx}\in\mathcal{B}^{\approx}}\sum_{t^{\perp}\in\mathcal{B}^{\perp}}f\left(s\left(t^{\approx}\right),s\left(t^{\perp}\right)\right) \\ 
     + \frac{1-p^{\approx}}{|\mathcal{B}|}\sum_{t^+\in\mathcal{B}^+}\sum_{t^{\approx}\in\mathcal{B}^{\approx}}f\left(s\left(t^+\right),s\left(t^{\approx}\right)\right)
\end{multline}
\noindent where $p^{\approx}$ is a hyperparameter that we call the \textit{share of truth} of schema-coherent negative triples. 

Note that, when applied to $\mathcal{L}_{\text{PHL}}$, our generic schema injection approach gives a formulation that contains a term separating schema-coherent from schema-incoherent negative triples that do not exist in the one proposed in~\cite{HubertMBM24}.
This additional term enforces a score difference between these two types of negatives. 

\section{Experiments}\label{sec:experiments}

\subsection{Experimental Protocol}

In the previous section, we proposed a generic framework for schema injection in loss functions, answering \textbf{RQ1}. 
To further assess our proposal, we need to evaluate our approach on datasets with incomplete schemas as is the case of real-world datasets (\textbf{RQ2}), and on subsets of the test sets where relations are fully signed, with domain only, with range only, and without signature (\textbf{RQ3}).
Our code as well as the commands for full reproducibility, are available online.\footnote{\label{footnote:github}\url{https://github.com/Wimmics/semantic-lossfunk}}

\paragraph{Baselines.} We evaluate whether our approach of schema injection into loss functions improves LP performance compared to the standard loss functions, and to the schema-driven loss functions proposed in Hubert et al.~\cite{HubertMBM24}. 
Note that Hubert et al. tested their approach on specific datasets they constructed, where all the entities are typed and all the relations have a domain and range. 
Therefore, we cannot use the results of their experiments and have to run their models on the datasets with incomplete schema selected for our experiments. Note also that this baseline only allows us to compare on the loss functions that were proposed by Hubert et al.~\cite{HubertMBM24}, even though our general approach also applies to the setwise loss functions. This latter family of loss functions is left as future work. 

\paragraph{Datasets.}\label{sec:experimented-datasets}
We choose datasets that are broadly accepted by the LP community, namely \emph{NELL-995}, \emph{DB100k}, and \emph{YAGO3-10} introduced by, respectively: \cite{XiongHW17}, \cite{WangWGD18}, and \cite{MahdisoltaniBS15}. 
\emph{NELL-995} is a subset of a KG generated by information extraction; 
\emph{DB100k} is a subset of a KG built by crowdsourcing, and \emph{YAGO3-10} is a subset of several KGs. 
The different natures of these datasets allow us to evaluate the genericity of our approach. 
For schema injection, we consider the semantic extensions of these datasets proposed by Robert et al.~\cite{EnrichedDatasets} and named \emph{NELL-995+}, \emph{DB100k+} and \emph{YAGO3-10+}. 
They have the exact same triples and splits than the original datasets, and include the associated schema retrieved from their respective original KGs. 
NELL-995+ and YAGO3-10+ contain entity types that were augmented by inference over the axioms of subsumption, domain and range. DB100k+ entity types were only augmented with subsumption axioms since domain and range could add noisy data (\textit{e.g. England of type Country, Horse
Race and Music Genre}). 
After this type enrichment, in our experiments, we consider entity types under the closed world assumption, \textit{i.e.} if an entity is not an instance of a domain or a range, it can be used to generate schema-incoherent negative triples.
Note that the schemas are incomplete, i.e. not all relations have a domain and a range, and not all entities are typed. 
A summary of \emph{NELL-995+} and \emph{DB100k+} and \emph{YAGO3-10+} is presented in Table~\ref{tab:datasets-metrics}. 

\begin{table*}
    \caption{Statistics of the NELL-995+, DB100k+, and YAGO3-10+ datasets.}
    \label{tab:datasets-metrics}
    \centering
    \resizebox{\textwidth}{!}{
        \begin{tabular}{lrrrrrrrrrrr} 
         \toprule
         \multicolumn{1}{l}{Dataset} & \multicolumn{1}{c}{\# Train triples} & \multicolumn{1}{c}{\# Valid triples} & \multicolumn{1}{c}{\# Test triples} & \multicolumn{1}{c}{\# Entities} & \multicolumn{1}{c}{\# Typed entities} & \multicolumn{1}{c}{\# Types} & \multicolumn{1}{c}{\# Relations} & \multicolumn{1}{c}{\# Domains} & \multicolumn{1}{c}{\# Ranges} & \multicolumn{1}{c}{\# train triples per relation} \\
         \midrule
         NELL-995+ & 149,678 & 543 & 3,992  & 74,492 & 74,492 & 267 & 200 & 190 & 190 & 748.39 $\;\pm\;$ 1,362.18 \\
         DB100k+ & 597,572 & 50,000 & 50,000 & 99,604 & 92,558 & 289 & 470 & 354 & 361 & 1,271.43 $\;\pm\;$ 4,845.48 \\
         YAGO3-10+ & 1,079,040 & 5,000 & 5,000 & 123,182 & 121,009 & 93,937 & 37 & 37 & 28 & 29,163.24 $\;\pm\;$ 78,634.38 \\
         \bottomrule
        \end{tabular}
    }
\end{table*}

\paragraph{Models.}\label{sec:experimented-models}

We target representative members of each of the main families of KGEMs to evaluate the genericity of our approach. 
Each model is tested with the loss function from its original paper. 
The selected models, their family, their scoring function, and their loss function are detailed in Table~\ref{tab:selected-kgems}.

\paragraph{Grid Searches.}\label{sec:grid-search}
For each KGEM and its loss function in Table~\ref{tab:selected-kgems}, we perform the following grid searches:
\begin{description}
    \item[Long grid searches.] These grid searches aim at comparing the best performances that can be obtained using the standard loss functions, the schema-driven loss functions proposed in~\cite{HubertMBM24}, and the schema-driven loss functions defined according to our approach.
    Accordingly, Table~1 of the repository\footref{footnote:github} displays the core hyperparameter search space for the standard loss functions.
    For the schema-driven loss functions of~\cite{HubertMBM24} and our schema-driven loss functions, this core search space is augmented, respectively, by the $\epsilon$ factor search space and by the share of truth ($p^{\approx}$) search space. They are displayed in Table~2 of the repository.\footref{footnote:github}
    \item[Short grid searches.] These grid searches start from the best hyperparameters output by the long grid searches for the standard loss functions. Only a short grid search is then performed for the schema-driven loss functions, where only $\epsilon$ or $p^{\approx}$ varies according to Table~2 of the repository\footref{footnote:github} while the rest of the hyperparameters are frozen.
    This process aims at assessing whether a two-step ``standard-then-schema'' grid search, resulting in a smaller search space reusing the result of a previous core grid search, allows to maintain the performance of the schema-driven approaches, or if a long grid search is mandatory. 
\end{description}

\paragraph{Training.}\label{sec:training}

Each model is trained for 400 epochs, with a seed set to 7 and a checkpoint saved every 10 epochs. 
To ensure that performance differences between models or loss functions are not attributable to variations in negative sampling, we use a fixed negative sampling procedure. 
Specifically, for every positive triple in the training set, we generate schema-coherent and schema-incoherent negative triples through head corruption and tail corruption. For each of these four corruption types, up to 500 negative triples are generated.
Then, at each batch computation, the negative ratio is set to 1, \textit{i.e.}, for every positive triple in a training batch, one schema-coherent and one schema-incoherent negative triple are picked from the negatives previously generated.

\paragraph{Evaluation metrics.}\label{sec:evaluation-metrics} 

We evaluate LP performance using MRR, Hits@10, and Sem@10~\cite{HubertMBM23}.
The best model selected through grid search corresponds to the checkpoint achieving the highest MRR on the validation set, and we report the results on the test set. Statistical significance between two metric values is assessed using 95\% confidence intervals under a normal approximation. Two results are considered significantly different when their confidence intervals do not overlap, which approximately amounts to requiring an absolute difference of at least $\frac{2}{\sqrt{n}}$, where $n$ denotes the size of the test set.

\subsection{Results}

Table~\ref{tab:results} presents the MRR, Hits@10, and Sem@10 values of LP models trained with standard loss functions, the schema-driven loss functions defined by Hubert et al.~\cite{HubertMBM24}, and our proposed schema-driven loss functions on NELL-995+ and DB100k+, allowing to answer \textbf{RQ1} and \textbf{RQ2}. 
Table~\ref{tab:detailed-metrics} presents the MRR, Hits@10, and Sem@10 values of LP models trained with standard loss functions and our proposed schema-driven loss functions on DB100k+, distinguishing between subsets of the test dataset where triples have a fully-signed relation, a domain-only relation, a range-only relation, or a relation with no signature, allowing to answer \textbf{RQ3}.
Note that we could only use DB100k+ for this breakdown as NELL-995+ only contains triples with fully signed relations in its test set. 

\begin{table*}
    \caption{MRR, Hits@10, and Sem@10 of LP models trained with standard losses (STD), the schema-driven losses of~\cite{HubertMBM24}, and our schema-driven losses ($\mathcal{L}^s_\cdot$).
    Bold: best score per model.
    $\ddagger$: the approach's worst value across long and short searches is significantly higher than those of the other approaches (95\% CI: 3.17\% for NELL-995+, 0.89\% for DB100k+, 2.83\% for YAGO3-10+).
    Grey: significant difference between long and short searches for a KGEM-loss pair.
    $^+$: \cite{HubertMBM24} outperforms STD.
}
    \label{tab:results}
    \centering
    \resizebox{0.85\textwidth}{!}{
        \begin{tabular}{llrr|rrrr|rrrr|rrrr}
            \toprule
            \multirow{2}{*}{Loss} & 
            \multirow{2}{*}{KGEM} & 
            \multirow{2}{*}{Model} & 
            \multirow{2}{*}{Grid} & 
            \multicolumn{4}{c|}{NELL-995+} & 
            \multicolumn{4}{c|}{DB100k+} & 
            \multicolumn{4}{c}{YAGO3-10+} \\ 
            & & & & MRR & Hits@10 & Sem@10 & $\epsilon$/$p^\approx$ & MRR & Hits@10 & Sem@10 & $\epsilon$/$p^\approx$ & MRR & Hits@10 & Sem@10 & $\epsilon$/$p^\approx$ \\
            \midrule
            \multirow{17}{*}{$\mathcal{L}_{\text{PHL}}$} & \multirow{5}*{TransE} & STD & long & 0.334 & 0.444 & 0.540 & $NA$ & $\ddagger$\textbf{0.267} & \textbf{0.510} & 0.607 & $NA$ & 0.227 & 0.415 & 0.919 & $NA$ \\
             \cmidrule{3-16}
             & & \multirow{2}{*}{\cite{HubertMBM24}} & long & \cellcolor{lightgray} 0.325 & 0.419 & \cellcolor{lightgray} $^+$0.886 & $10^{-2}$ & 0.247 & 0.457 & $^+$$\ddagger$\textbf{0.836} & $10^{-2}$ & \cellcolor{lightgray} 0.155 & \cellcolor{lightgray} 0.279 & $^+$\textbf{0.998} & 0.5 \\
             & & & short & \cellcolor{lightgray} 0.281 & 0.390 & \cellcolor{lightgray} $^+$\textbf{0.931} & 0.75 & 0.247 & 0.457 & $^+$$\ddagger$\textbf{0.836} & $10^{-2}$ & \cellcolor{lightgray} 0.119 & \cellcolor{lightgray} 0.209 & $^+$0.997 & 0.5 \\
             \cmidrule{3-16}
             & & \multirow{2}{*}{$\mathcal{L}^s_{\cdot}$} & long & \textbf{0.391} & $\ddagger$0.501 & 0.923 & $10^{-1}$ & $\ddagger$\textbf{0.267} & 0.506 & \cellcolor{lightgray} 0.623 & $10^{-7}$ & \textbf{0.240} & \textbf{0.429} & 0.980 & $10^{-3}$ \\
             & & & short & $\ddagger$0.390 & \textbf{0.504} & 0.923 & $10^{-1}$ & $\ddagger$\textbf{0.267} & 0.508 & \cellcolor{lightgray} 0.613 & $10^{-9}$ & 0.235 & \textbf{0.429} & 0.965 & $10^{-3}$ \\
             \cmidrule{2-16}
             & \multirow{5}*{TransH} & STD & long & 0.354 & 0.457 & 0.485 & $NA$ & 0.260 & \textbf{0.504} & 0.600 & $NA$ & $\ddagger$\textbf{0.237} & 0.429 & 0.921 & $NA$ \\
             \cmidrule{3-16}
             &  & \multirow{2}{*}{\cite{HubertMBM24}} & long & 0.348 & 0.454 & \cellcolor{lightgray} $^+$0.871 & 0.5 & \cellcolor{lightgray} 0.258 & \cellcolor{lightgray} 0.471 & \cellcolor{lightgray} $^+$\textbf{0.840} & $10^{-2}$ & \cellcolor{lightgray} 0.162 & \cellcolor{lightgray} 0.291 & $^+$0.994 & 0.5 \\
             &  & & short & 0.322 & 0.436 & \cellcolor{lightgray} $^+$\textbf{0.948} & 0.5 & \cellcolor{lightgray} 0.247 & \cellcolor{lightgray} 0.459 & \cellcolor{lightgray} $^+$$\ddagger$0.826 & 0.75 & \cellcolor{lightgray} 0.124 & \cellcolor{lightgray} 0.211 & $^+$\textbf{0.997} & 0.25 \\
             \cmidrule{3-16}
             &  & \multirow{2}{*}{$\mathcal{L}^s_{\cdot}$} & long & $\ddagger$0.397 & $\ddagger$0.508 & 0.938 & $10^{-1}$ & \cellcolor{lightgray} \textbf{0.272} & \textbf{0.504} & \cellcolor{lightgray} 0.773 & $10^{-1}$ & $\ddagger$\textbf{0.237} & \textbf{0.437} & 0.966 & $10^{-3}$ \\
             & & & short & \textbf{0.399} & \textbf{0.514} & 0.936 & $10^{-1}$ & \cellcolor{lightgray} 0.260 & 0.503 & \cellcolor{lightgray} 0.594 & $10^{-7}$ & $\ddagger$\textbf{0.237} & \textbf{0.437} & 0.966 & $10^{-3}$ \\
             \cmidrule{2-16}
             & \multirow{5}*{DistMult} & STD & long & 0.247 & 0.330 & 0.375 & $NA$ & 0.246 & 0.415 & 0.391 & $NA$ & \textbf{0.190} & 0.342 & 0.767 & $NA$ \\
             \cmidrule{3-16}
             & & \multirow{2}{*}{\cite{HubertMBM24}} & long & $^+$0.255 & $^+$0.342 & $^+$0.512 & $10^{-2}$ & $^+$0.257 & \cellcolor{lightgray} $^+$0.434 & \cellcolor{lightgray} $^+$0.649 & 0.5 & 0.174 & 0.298 & $^+$$\ddagger$0.965 & $10^{-1}$ \\
             & & & short & $^+$0.253 & $^+$0.344 & $^+$0.543 & $10^{-2}$ & $^+$0.255 & \cellcolor{lightgray} $^+$0.425 & \cellcolor{lightgray} $^+$0.628 & 0.5 & 0.176 & 0.307 & $^+$\textbf{0.972} & $10^{-2}$ \\
             \cmidrule{3-16}
             & & \multirow{2}{*}{$\mathcal{L}^s_{\cdot}$} & long & 0.268 & 0.365 & \textbf{0.931} & $10^{-1}$ & $\ddagger$\textbf{0.279} & $\ddagger$\textbf{0.455} & $\ddagger$\textbf{0.756} & $10^{-1}$ & 0.188 & 0.330 & \cellcolor{lightgray} 0.852 & $10^{-5}$ \\
             & & & short & \textbf{0.272} & \textbf{0.374} & $\ddagger$0.915 & $10^{-1}$ & $\ddagger$\textbf{0.279} & $\ddagger$\textbf{0.455} & $\ddagger$\textbf{0.756} & $10^{-1}$ & 0.188 & \textbf{0.348} & \cellcolor{lightgray} 0.771 & $10^{-7}$ \\
            \midrule
            \multirow{12}*{$\mathcal{L}_{\text{BCEL}}$} & \multirow{5}*{ConvE} & STD & long & 0.416 & 0.527 & 0.855 & $NA$ & 0.407 & 0.562 & 0.799 & $NA$ & 0.457 & 0.631 & 0.974 & $NA$ \\
            \cmidrule{3-16}
             &  & \multirow{2}{*}{\cite{HubertMBM24}} & long & $^+$\textbf{0.429} & $^+$\textbf{0.539} & $^+$\textbf{0.899} & $10^{-5}$ & $^+$\textbf{0.408} & $^+$\textbf{0.568} & $^+$$\ddagger$\textbf{0.824} & $10^{-5}$ & $^+$\textbf{0.476} & $^+$\textbf{0.647} & $^+$\textbf{0.975} & $10^{-5}$ \\
             &  & & short & $^+$\textbf{0.429} & $^+$\textbf{0.539} & $^+$\textbf{0.899} & $10^{-5}$ & $^+$\textbf{0.408} & $^+$\textbf{0.568} & $^+$$\ddagger$\textbf{0.824} & $10^{-5}$ & $^+$\textbf{0.476} & $^+$\textbf{0.647} & $^+$\textbf{0.975} & $10^{-5}$ \\
             \cmidrule{3-16}
             &  & \multirow{2}{*}{$\mathcal{L}^s_{\cdot}$} & long & 0.418 & 0.521 & 0.850 & $10^{-9}$ & \textbf{0.408} & \textbf{0.568} & $\ddagger$\textbf{0.824} & $10^{-9}$ & \textbf{0.476} & \textbf{0.647} & \textbf{0.975} & $10^{-5}$ \\
              & & & short & 0.425 & 0.535 & 0.869 & $10^{-5}$ & \textbf{0.408} & \textbf{0.568} & $\ddagger$\textbf{0.824} & $10^{-9}$ & \textbf{0.476} & \textbf{0.647} & \textbf{0.975} & $10^{-5}$ \\
             \cmidrule{2-16}
             & \multirow{5}*{TuckER} & STD & long & \textbf{0.429} & 0.537 & 0.823 & $NA$ & \textbf{0.367} & \textbf{0.547} & 0.829 & $NA$ & 0.271 & 0.437 & 0.990 & $NA$ \\
             \cmidrule{3-16}
             &  & \multirow{2}{*}{\cite{HubertMBM24}} & long & \textbf{0.429} & $^+$0.540 & $^+$\textbf{0.860} & $10^{-5}$ & 0.362 & 0.535 & $^+$0.838 & $10^{-5}$ & 0.203 & 0.342 & $^+$\textbf{1.000} & $10^{-5}$ \\
             &  & & short & \textbf{0.429} & $^+$0.540 & $^+$\textbf{0.860} & $10^{-5}$ & 0.361 & 0.544 & $^+$\textbf{0.839} & $10^{-5}$ & 0.203 & 0.341 & $^+$0.999 & $10^{-5}$ \\
             \cmidrule{3-16}
             &  & \multirow{2}{*}{$\mathcal{L}^s_{\cdot}$} & long & \textbf{0.429} & \textbf{0.543} & 0.858 & $10^{-7}$ & 0.365 & 0.545 & 0.831 & $10^{-9}$ & \textbf{0.272} & \textbf{0.439} & 0.973 & $10^{-7}$ \\
             & & & short & \textbf{0.429} & \textbf{0.543} & 0.858 & $10^{-7}$ & 0.365 & 0.545 & 0.831 & $10^{-5}$ & \textbf{0.272} & \textbf{0.439} & 0.973 & $10^{-7}$ \\
            \midrule
             \multirow{5}*{$\mathcal{L}_{\text{PLL}}$} & \multirow{5}*{ComplEx} & STD & long & 0.323 & 0.407 & 0.261 & $NA$ & 0.342 & 0.447 & 0.468 & $NA$ & $\ddagger$\textbf{0.324} & $\ddagger$\textbf{0.495} & 0.811 & $NA$ \\
             \cmidrule{3-16}
             &  & \multirow{2}{*}{\cite{HubertMBM24}} & long & 0.261 & 0.350 & \cellcolor{lightgray} $^+$0.389 & 0.2 & 0.239 & \cellcolor{lightgray} $^+$0.449 & \cellcolor{lightgray} $^+$0.507 & 0.2 & 0.255 & 0.429 & $^+$\textbf{0.876} & 0.05 \\
             &  &  & short & 0.249 & 0.341 & \cellcolor{lightgray} $^+$0.350 & 0.2 & 0.243 & \cellcolor{lightgray} 0.438 & \cellcolor{lightgray} 0.463 & 0.05 & 0.249 & 0.421 & $^+$$\ddagger$0.873 & 0.05 \\
             \cmidrule{3-16}
             &  & \multirow{2}{*}{$\mathcal{L}^s_{\cdot}$} & long & $\ddagger$\textbf{0.367} & $\ddagger$\textbf{0.454} & $\ddagger$\textbf{0.655} & $10^{-1}$ & $\ddagger$\textbf{0.366} & $\ddagger$\textbf{0.527} & $\ddagger$\textbf{0.680} & $10^{-1}$ & $\ddagger$\textbf{0.324} & $\ddagger$\textbf{0.495} & 0.811 & $10^{-7}$ \\
             & & & short & $\ddagger$\textbf{0.367} & $\ddagger$\textbf{0.454} & $\ddagger$\textbf{0.655} & $10^{-1}$ & $\ddagger$\textbf{0.366} & $\ddagger$\textbf{0.527} & $\ddagger$\textbf{0.680} & $10^{-1}$ & $\ddagger$\textbf{0.324} & $\ddagger$\textbf{0.495} & 0.811 & $10^{-7}$ \\
            \bottomrule
        \end{tabular}
    }
\end{table*}

\begin{table*}
    \caption{Metrics on DB100k+ with test triples split by the availability of their relation signatures.
    Bold: best result between STD and $\mathcal{L}^s_\cdot$; $\ddagger$: significant difference (95\% CI: 1.56\% for domain \& range, 3.37\% for domain only, 1.27\% for range only, 2.79\% for no signature).
    $NA$: Sem@10 cannot be computed because no relation signature is known.}
    \label{tab:detailed-metrics}
    \centering
    \resizebox{\textwidth}{!}{
        \begin{tabular}{llr|rr|rr|rr|rr|rr|rr|rr|rr}
             \multirow{3}{*}{Loss} & \multirow{3}{*}{Model} & \multirow{3}{*}{Metric} & \multicolumn{4}{c|}{Domain \& Range ($n=16,517$)} & \multicolumn{4}{c|}{Domain Only ($n=3,527$)} & \multicolumn{4}{c|}{Range Only ($n=24,827$)} & \multicolumn{4}{c}{No Signature ($n=5,129$)} \\
              & & & \multicolumn{2}{c}{Head} & \multicolumn{2}{c|}{Tail} & \multicolumn{2}{c}{Head} & \multicolumn{2}{c|}{Tail} & \multicolumn{2}{c}{Head} & \multicolumn{2}{c|}{Tail} & \multicolumn{2}{c}{Head} & \multicolumn{2}{c}{Tail} \\
              & & & \multicolumn{1}{c}{STD} & \multicolumn{1}{c|}{$\mathcal{L}^s_\cdot$} & \multicolumn{1}{c}{STD} & \multicolumn{1}{c|}{$\mathcal{L}^s_\cdot$} & \multicolumn{1}{c}{STD} & \multicolumn{1}{c|}{$\mathcal{L}^s_\cdot$} & \multicolumn{1}{c}{STD} & \multicolumn{1}{c|}{$\mathcal{L}^s_\cdot$} & \multicolumn{1}{c}{STD} & \multicolumn{1}{c|}{$\mathcal{L}^s_\cdot$} & \multicolumn{1}{c}{STD} & \multicolumn{1}{c|}{$\mathcal{L}^s_\cdot$} & \multicolumn{1}{c}{STD} & \multicolumn{1}{c|}{$\mathcal{L}^s_\cdot$} & \multicolumn{1}{c}{STD} & \multicolumn{1}{c}{$\mathcal{L}^s_\cdot$} \\
              \midrule
              \multirow{9}{*}{$\mathcal{L}_{\text{PHL}}$} & \multirow{3}{*}{TransE} & MRR & 0.151 & \textbf{0.153} & 0.326 & \textbf{0.328} & 0.149 & \textbf{0.158} & 0.627 & \textbf{0.647} & \textbf{0.152} & 0.147 & \textbf{0.369} & 0.364 & 0.160 & \textbf{0.163} & \textbf{0.427} & \textbf{0.427} \\
              & & Hits@10 & 0.326 & \textbf{0.327} & \textbf{0.586} & 0.580 & 0.285 & \textbf{0.295} & 0.803 & \textbf{0.804} & \textbf{0.370} & 0.361 & \textbf{0.699} & 0.693 & \textbf{0.338} & 0.335 & \textbf{0.706} & 0.703 \\
              & & Sem@10 & 0.687 & $\ddagger$\textbf{0.707} & 0.643 & \textbf{0.646} & 0.645 & \textbf{0.661} & \textit{NA} & \textit{NA} & \textit{NA} & \textit{NA} & 0.465 & \textbf{0.469} & \textit{NA} & \textit{NA} & \textit{NA} & \textit{NA} \\
              \cmidrule{2-19}
              & \multirow{3}{*}{TransH} & MRR & 0.148 & $\ddagger$\textbf{0.194} & 0.323 & $\ddagger$\textbf{0.353} & 0.141 & 0.186 & \textbf{0.611} & 0.585 & \textbf{0.154} & 0.145 & 0.363 & $\ddagger$\textbf{0.370} & \textbf{0.145} & 0.141 & $\ddagger$\textbf{0.395} & 0.357 \\
              & & Hits@10 & 0.320 & $\ddagger$\textbf{0.348} & \textbf{0.583} & 0.581 & 0.293 & $\ddagger$\textbf{0.369} & $\ddagger$\textbf{0.803} & 0.744 & \textbf{0.363} & 0.352 & 0.689 & \textbf{0.694} & \textbf{0.328} & 0.326 & $\ddagger$\textbf{0.695} & 0.668 \\
              & & Sem@10 & 0.664 & $\ddagger$\textbf{0.872} & 0.644 & $\ddagger$\textbf{0.807} & 0.666 & $\ddagger$\textbf{0.800} & \textit{NA} & \textit{NA} & \textit{NA} & \textit{NA} & 0.463 & $\ddagger$\textbf{0.597} & \textit{NA} & \textit{NA} & \textit{NA} & \textit{NA} \\
              \cmidrule{2-19}
              & \multirow{3}{*}{DistMult} & MRR & 0.106 & $\ddagger$\textbf{0.156} & 0.302 & \textbf{0.305} & 0.067 & $\ddagger$\textbf{0.105} & 0.637 & $\ddagger$\textbf{0.675} & 0.146 & $\ddagger$\textbf{0.182} & 0.387 & $\ddagger$\textbf{0.420} & 0.068 & \textbf{0.082} & 0.356 & \textbf{0.373} \\
              & & Hits@10 & 0.216 & $\ddagger$\textbf{0.273} & 0.498 & \textbf{0.502} & 0.126 & \textbf{0.137} & 0.768 & $\ddagger$\textbf{0.812} & 0.295 & $\ddagger$\textbf{0.333} & 0.629 & $\ddagger$\textbf{0.658} & 0.162 & $\ddagger$\textbf{0.202} & 0.577 & \textbf{0.598} \\
              & & Sem@10 & 0.318 & $\ddagger$\textbf{0.824} & 0.512 & $\ddagger$\textbf{0.772} & 0.345 & $\ddagger$\textbf{0.693} & \textit{NA} & \textit{NA} & \textit{NA} & \textit{NA} & 0.422 & $\ddagger$\textbf{0.656} & \textit{NA} & \textit{NA} & \textit{NA} & \textit{NA} \\
              \midrule
              \multirow{6}{*}{$\mathcal{L}_{\text{BCEL}}$} & \multirow{3}{*}{ConvE} & MRR & 0.242 & \textbf{0.244} & 0.431 & \textbf{0.433} & \textbf{0.296} & 0.282 & 0.733 & \textbf{0.736} & 0.312 & \textbf{0.314} & 0.558 & \textbf{0.560} & \textbf{0.288} & 0.286 & 0.568 & \textbf{0.573} \\
              & & Hits@10 & 0.367 & \textbf{0.371} & \textbf{0.620} & 0.617 & 0.469 & \textbf{0.472} & 0.855 & \textbf{0.857} & 0.423 & \textbf{0.425} & 0.745 & \textbf{0.748} & \textbf{0.447} & 0.441 & 0.769 & \textbf{0.771} \\
              & & Sem@10 & 0.858 & \textbf{0.861} & \textbf{0.769} & 0.768 & \textbf{0.819} & \textbf{0.819} & \textit{NA} & \textit{NA} & \textit{NA} & \textit{NA} & \textbf{0.732} & 0.729 & \textit{NA} & \textit{NA} & \textit{NA} & \textit{NA} \\
              \cmidrule{2-19}
              & \multirow{3}{*}{TuckER} & MRR & 0.228 & \textbf{0.230} & \textbf{0.427} & 0.425 & \textbf{0.282} & 0.268 & \textbf{0.745} & 0.741 & \textbf{0.241} & 0.240 & 0.490 & \textbf{0.493} & 0.245 & \textbf{0.248} & 0.559 & \textbf{0.563} \\
              & & Hits@10 & \textbf{0.370} & 0.366 & \textbf{0.629} & 0.624 & \textbf{0.478} & 0.473 & \textbf{0.870} & 0.865 & \textbf{0.382} & 0.381 & 0.712 & \textbf{0.716} & 0.446 & \textbf{0.449} & 0.775 & \textbf{0.776} \\
              & & Sem@10 & \textbf{0.907} & 0.905 & \textbf{0.789} & \textbf{0.789} & \textbf{0.829} & 0.805 & \textit{NA} & \textit{NA} & \textit{NA} & \textit{NA} & \textbf{0.748} & \textbf{0.748} & \textit{NA} & \textit{NA} & \textit{NA} & \textit{NA} \\
              \midrule
              \multirow{3}{*}{$\mathcal{L}_{\text{PLL}}$} & \multirow{3}{*}{ComplEx} & MRR & 0.187 & $\ddagger$\textbf{0.219} & 0.322 & $\ddagger$\textbf{0.404} & \textbf{0.155} & 0.152 & 0.606 & $\ddagger$\textbf{0.655} & $\ddagger$\textbf{0.323} & 0.290 & 0.465 & $\ddagger$\textbf{0.500} & $\ddagger$\textbf{0.208} & 0.174 & 0.483 & \textbf{0.510} \\
              & & Hits@10 & 0.277 & $\ddagger$\textbf{0.340} & 0.451 & $\ddagger$\textbf{0.578} & \textbf{0.276} & \textbf{0.276} & 0.679 & $\ddagger$\textbf{0.762} & 0.394 & $\ddagger$\textbf{0.424} & 0.578 & $\ddagger$\textbf{0.707} & 0.335 & $\ddagger$\textbf{0.364} & 0.680 & $\ddagger$\textbf{0.756} \\
              & & Sem@10 & 0.597 & $\ddagger$\textbf{0.803} & 0.383 & $\ddagger$\textbf{0.741} & 0.590 & \textbf{0.616} & \textit{NA} & \textit{NA} & \textit{NA} & \textit{NA} & 0.313 & $\ddagger$\textbf{0.499} & \textit{NA} & \textit{NA} & \textit{NA} & \textit{NA} \\
              \bottomrule
        \end{tabular}
    }
\end{table*}

\section{Discussion}\label{sec:discussion}

\subsection{Our General Schema Injection Approach Outperforms SOTA}\label{sec:results-rq1rq2}

Overall, the results reported in Table~\ref{tab:results} show that our proposed general approach to schema injection outperforms state-of-the-art approaches on both rank-based metrics (MRR and Hits@10) and semantic-based metrics (Sem@10). These results allow us to answer \textbf{RQ1} and \textbf{RQ2}.

Robert et al.~\cite{RobertMF26} showed that the schema-driven losses proposed in~\cite{HubertMBM24} do not improve rank-based performance on datasets with incomplete schemas, but only increase semantic capture, in contrast to the improvements originally reported on datasets with complete schemas~\cite{HubertMBM24}. Our results in Table~\ref{tab:results} are consistent with this observation.

In contrast, our general schema-injection approach outperforms both the standard losses and those proposed in~\cite{HubertMBM24} in terms of rank-based performance: our approach got the best MRR on 15 out of 18 comparisons, with statistically significant gains in most cases. At the same time, it achieves semantic capture that is comparable to that of~\cite{HubertMBM24} in most cases. Since a schema can be viewed as a summary of a KG, incorporating it during training provides additional relevant information, thereby enabling KGEMs to better capture structural patterns and improve link prediction (LP) performance.

However, the performance gains obtained by our approach, together with the degradation observed for~\cite{HubertMBM24}, highlight the importance of the schema-injection mechanism. In particular:
\begin{description}
    \item[BCEL.] The loss proposed in~\cite{HubertMBM24} is equivalent to the formulation of $\mathcal{L}_{\text{BCEL}}^s$ obtained by applying our general approach to the corresponding loss expression. The differences observed in Table~\ref{tab:results} therefore result from the use of different hyperparameter values for $\epsilon$ and $p^\approx$.
    \item[PHL.] Unlike $\mathcal{L}_{\text{PHL}}^s$, the loss proposed in~\cite{HubertMBM24} does not explicitly separate the scores of coherent and incoherent negatives, potentially making them harder to distinguish in training.
    \item[PLL.] The loss proposed in~\cite{HubertMBM24} randomly treats coherent negatives as either negatives or positives at each batch computation, which may hinder convergence. In contrast, $\mathcal{L}_{\text{PLL}}^s$ treats coherent negatives as both positives and negatives at each training step, which may alleviate this issue.
\end{description}

Furthermore, positive triples in the test set are generally schema-coherent when associated with the schema. Since our proposed approach is designed to increase the scores of schema-coherent triples, it consequently increases the scores and ranks of such positive test triples, thereby improving LP performance.

Note that the negative-sampling procedure used to train KGEMs may generate negative triples that are actually valid but missing from the KG. Such triples are also generally schema-coherent and therefore have their scores increased by our approach. This can be beneficial, particularly in an operational KG completion setting, where the ground truth is unavailable.

\subsection{Schema Information Is Always Helpful}\label{sec:results-rq3}

Table~\ref{tab:detailed-metrics} presents the results of our experiments on DB100k+, broken down by prediction target, \textit{i.e.}, head or tail prediction, and by the availability of the signature of the triple's relation, \textit{i.e.}, domain and range, domain only, range only, or neither domain nor range. We focus on DB100k+ because it is the only one of the three datasets that contains thousands of triples in each category. The other two datasets contain too few triples in each category to yield statistically significant results.
Table~\ref{tab:detailed-metrics} shows that our proposed general schema-injection approach ($\mathcal{L}^s_\cdot$) improves the performance on most cases compared to the STD baseline,
except for head prediction on range-only triples and on triples without signature. These results answer~\textbf{RQ3}.

Interestingly, domain injection benefits tail prediction, while range injection does not benefit head prediction. For instance, domain injection improves tail prediction for domain-only triples for 4 out of 6 models by up to 4.9 percentage points in MRR and 8.3 percentage points in Hits@10.
On the contrary, range injection has no clear effect on head prediction: Hits@10 increases 3 times and decreases 3 times.
This effect can be explained by the fact that schema injection does not only affect the embeddings of the targeted elements (\textit{i.e.}, the head for domain injection and the tail for range injection), but also those of connected elements (\textit{i.e.}, relations, tails, or heads) through the learning process, thereby propagating the effect of schema information. The asymmetry between the performance gains for tail prediction with domain injection and head prediction with range injection may be related to relation cardinalities (1-1, 1-N, N-1, N-M), which may cause the relation domain to be exposed more frequently as a training signal~\cite{robertMF26b}.

For triples with no signature, schema injection still improves performance for tail prediction: MRR improves or is on par 5 times out of 6, with up to 2.7 percentage points in MRR and 7.6 percentage points in Hits@10. This can similarly be explained by the indirect effect of schema injection: although these triples are not directly associated with the schema, their head or tail entities may participate in other triples that directly benefit from schema injection, thereby allowing the injected schema information to indirectly affect their representations. 
On these triples, the observed asymmetry between head and tail prediction might again come from relation cardinality, as for domain-only triples.

\subsection{No Need for a Large Hyperparameter Search}

The results reported in Table~\ref{tab:results} show that our approach, unlike that of Hubert~et al., exhibits no significant difference in MRR, Hits@10, or Sem@10 between long and short grid searches (except for TransE and TransH on DB100k+). 
This suggests that there is no need to search the full (standard + schema) hyperparameter space, and that our approach can preserve performance with a more frugal schema-only hyperparameter tuning, reusing core hyperparameter values previously obtained for a standard LP model.
Additionally, performance stability also hints that the performance of our approach are less sensitive to the choice of hyperparameters.

\subsection{Share of Truth Value and Training Signal}

Results in Table~\ref{tab:results} suggest that the optimal value of the share of truth resulting from the grid searches is inversely related to the amount of training signal available for learning schema information: models receiving richer relation-specific evidence appear to rely less on explicitly injected schema information.

\paragraph{1-N scorer architecture requires less emphasis on schema injection.}
Table~\ref{tab:results} shows that ConvE and TuckER require lower values of share of truth than the other models.
This may be attributed to their underlying 1-N scoring architecture: rather than evaluating the plausibility of an individual triple $(h,r,t)$ in isolation, they simultaneously compute scores for all candidate tails associated with the query $(h,r,?)$.
Thus, for each training query, the model jointly considers the entire entity set as potential tails, effectively casting link prediction as a classification problem over all entities.
This formulation provides a richer and more structured training signal for learning relation-specific patterns and may consequently facilitate the acquisition of schema information directly from the observed triples.
In turn, this could reduce the marginal benefit of explicitly injected schema information, resulting in the observed lower values of share of truth.
This interpretation is consistent with the findings of~\cite{robertMF26b}, which show that, without schema injection, 1-N scorers are better able to learn schema information from the observed data.

\paragraph{Impact of dataset characteristics.}
Table~\ref{tab:datasets-metrics} reports the number of training triples per relation for each of the considered datasets.
In Table~\ref{tab:results}, we observe that, for models other than 1-N scorers, share of truth values tend to be higher on NELL-995+, which is the dataset with the fewest training triples per relation.
This suggests again a negative relationship between the amount of relation-specific training data and the share of truth required for schema learning.
We posit that a greater number of training triples per relation provides richer evidence from which models can infer relation-specific schema regularities directly, thereby reducing their reliance on explicitly injected schema information.
Thus, the dataset-level results provide complementary evidence to the architectural comparison above: both suggest that richer training signals can facilitate schema learning from observed triples and consequently reduce the need for schema injection. This should be further investigated. 

\section{Conclusion and Future Work}\label{sec:conclusion}

In this paper, we proposed a general approach to perform schema injection in loss functions for link prediction. 
Compared to the state of the art, experiments on datasets with incomplete schema showed significant improvements in MRR, Hits@10, and Sem@10 metrics for a large majority of models from the main families of KGEMs. 
Our schema-driven losses not only benefit triples with known relation signature but also triples with partial or no relation signature, showcasing the general enhancement brought by our neuro-symbolic approach.
In future work, we plan to experiment with relation-specific share of truth values to improve results further and explore additional combinations of models and loss functions, including setwise loss functions. 

\begin{acks}
Experiments presented in this paper were carried out using the Grid'5000 testbed, supported by a scientific interest group hosted by Inria and including CNRS, RENATER and several Universities as well as other organizations (see \url{https://www.grid5000.fr}). This work was supported by the French government through the France 2030 investment plan managed by the National Research Agency (ANR), as part of the Initiative of Excellence Université Côte d’Azur under reference number \href{https://anr.fr/ProjetIA-15-IDEX-0001}{ANR-15-IDEX-01}.
\end{acks}

\bibliographystyle{ACM-Reference-Format}
\bibliography{references}

@book{2021Hogan,
	title        = {Knowledge Graphs},
	author       = {Aidan Hogan and others},
	year         = {2021},
	series       = {Synthesis Lectures on Data, Semantics, and Knowledge},
}

@article{abs-2312-04997,
	title        = {Beyond Transduction: {A} Survey on Inductive, Few Shot, and Zero Shot Link Prediction in Knowledge Graphs},
	author       = {Nicolas Hubert and Pierre Monnin and Heiko Paulheim},
	year         = {2023},
	journal      = {CoRR},
}

@inproceedings{BalazevicAH19,
	title        = {TuckER: Tensor Factorization for Knowledge Graph Completion},
	author       = {Ivana Balazevic and Carl Allen and Timothy M. Hospedales},
	year         = {2019},
	booktitle    = {The 2019 Conf. on Empirical Methods in Natural Language Processing and the 9th Int. Joint Conf. on Natural Language Processing, {EMNLP-IJCNLP}},
}

@inproceedings{BordesUGWY13,
	title        = {Translating Embeddings for Modeling Multi-relational Data},
	author       = {Antoine Bordes and others},
	year         = {2013},
	booktitle    = {Advances in Neural Information Processing Systems 26}
}

@article{dAmatoMMS23,
	title        = {Machine Learning and Knowledge Graphs: Existing Gaps and Future Research Challenges},
	author       = {Claudia d'Amato and others},
	year         = {2023},
	journal      = {{TGDK}},
    volume       = {1},
    number       = {1},
}

@inproceedings{dAmatoQF21,
	title        = {Injecting Background Knowledge into Embedding Models for Predictive Tasks on Knowledge Graphs},
	author       = {Claudia d'Amato and Nicola Flavio Quatraro and Nicola Fanizzi},
	year         = {2021},
	booktitle    = {The Semantic Web - 18th Int. Conf., {ESWC}, Virtual Event, Proc.},
}

@inproceedings{DettmersMS018,
	title        = {Convolutional 2D Knowledge Graph Embeddings},
	author       = {Tim Dettmers and others},
	year         = {2018},
	booktitle    = {The 32nd {AAAI} Conf. on Artificial Intelligence, (AAAI-18)},
}

@inproceedings{DuvenaudMABHAA15,
	title        = {Convolutional Networks on Graphs for Learning Molecular Fingerprints},
	author       = {David Duvenaud and others},
	year         = {2015},
	booktitle    = {Advances in Neural Information Processing Systems}
}

@inproceedings{EnrichedDatasets,
	title        = {Semantically Enriched Datasets for Link Prediction: {DB100k+}, {NELL-995+} and {YAGO3-10+}},
	author       = {Nicolas Robert and Pierre Monnin and Catherine Faron},
	year         = {2025},
	booktitle    = {The Advanced Neuro-Symbolic Applications workshop, {ANSyA}, co-located with {ECAI}}
}

@article{HubertMBM23,
	title        = {Sem@\emph{K}: Is my knowledge graph embedding model semantic-aware?},
	author       = {Nicolas Hubert and others},
	year         = {2023},
	journal      = {Semantic Web},
    volume       = {14},
    number       = {6},
}

@inproceedings{HubertMBM24,
	title        = {Treat Different Negatives Differently: Enriching Loss Functions with Domain and Range Constraints for Link Prediction},
	author       = {Nicolas Hubert and others},
	year         = {2024},
	booktitle    = {The Semantic Web - 21st Int. Conf., {ESWC}},
}

@inproceedings{IanaP20,
	title        = {More is not Always Better: The Negative Impact of A-box Materialization on RDF2vec Knowledge Graph Embeddings},
	author       = {Andreea Iana and Heiko Paulheim},
	year         = {2020},
	booktitle    = {Workshops of the 29th {ACM} Int. Conf. on Information and Knowledge Management}
}

@article{JiPCMY22,
	title        = {A Survey on Knowledge Graphs: Representation, Acquisition, and Applications},
	author       = {Shaoxiong Ji and others},
	year         = {2022},
	journal      = {{IEEE} Trans. Neural Networks Learn. Syst.},
    volume       = {33},
    number       = {2},
}

@inproceedings{KadlecBK17,
  author       = {Rudolf Kadlec and Ondrej Bajgar and Jan Kleindienst},
  title        = {Knowledge Base Completion: Baselines Strike Back},
  booktitle    = {The 2nd Workshop on Representation Learning for NLP, Rep4NLP@ACL},
  year         = {2017},
}

@inproceedings{KipfW17,
	title        = {Semi-Supervised Classification with Graph Convolutional Networks},
	author       = {Thomas N. Kipf and Max Welling},
	year         = {2017},
	booktitle    = {5th Int. Conf. on Learning Representations}
}

@inproceedings{MahdisoltaniBS15,
	title        = {{YAGO3:} {A} Knowledge Base from Multilingual Wikipedias},
	author       = {Farzaneh Mahdisoltani and Joanna Biega and Fabian M. Suchanek},
	year         = {2015},
	booktitle    = {Seventh Biennial Conf. on Innovative Data Systems Research, {CIDR}}
}

@inproceedings{MinerviniCMNV17,
	title        = {Regularizing Knowledge Graph Embeddings via Equivalence and Inversion Axioms},
	author       = {Pasquale Minervini and others},
	year         = {2017},
	booktitle    = {Machine Learning and Knowledge Discovery in Databases - European Conf., {ECML} {PKDD}},
}

@article{MonninRNC22,
	title        = {Discovering alignment relations with Graph Convolutional Networks: {A} biomedical case study},
	author       = {Pierre Monnin and others},
	year         = {2022},
	journal      = {Semantic Web},
    volume       = {13},
    number       = {3},
}

@inproceedings{NickelTK11,
	title        = {A Three-Way Model for Collective Learning on Multi-Relational Data},
	author       = {Maximilian Nickel and Volker Tresp and Hans{-}Peter Kriegel},
	year         = {2011},
	booktitle    = {The 28th Int. Conf. on Machine Learning, {ICML}}
}

@inproceedings{robertMF26b,
	title        = {{What Drives Schema Capture in Link Prediction?}},
	author       = {Robert, Nicolas and Monnin, Pierre and Faron, Catherine},
	year         = 2026,
	booktitle	 = {{Joint Proceedings of Industry, Doctoral Consortium, Posters and Demos of the 25th International Semantic Web Conference (ISWC 2026)}},
}

@inproceedings{RobertMF26,
	title        = {{Schema Injection in the Wild for Link Prediction: Lessons Learned from Incomplete Schema Cases}},
	author       = {Robert, Nicolas and Monnin, Pierre and Faron, Catherine},
	year         = 2026,
	booktitle    = {{Joint Proceedings of Posters, Demos, Workshops, and Tutorials of the 22nd International Conference on Semantic Systems (SEMANTiCS 2026)}},
}

@inproceedings{RuffinelliBG20,
  author       = {Daniel Ruffinelli and Samuel Broscheit and Rainer Gemulla},
  title        = {You {CAN} Teach an Old Dog New Tricks! On Training Knowledge Graph Embeddings},
  booktitle    = {8th Int. Conf. on Learning Representations, {ICLR}},
  year         = {2020},
}

@inproceedings{SchlichtkrullKB18,
	title        = {Modeling Relational Data with Graph Convolutional Networks},
	author       = {Michael Sejr Schlichtkrull and others},
	year         = {2018},
	booktitle    = {The Semantic Web - 15th Int. Conf., {ESWC}},
}

@inproceedings{SunDNT19,
	title        = {RotatE: Knowledge Graph Embedding by Relational Rotation in Complex Space},
	author       = {Zhiqing Sun and others},
	year         = {2019},
	booktitle    = {7th Int. Conf. on Learning Representations, {ICLR}}
}

@inproceedings{TrouillonWRGB16,
	title        = {Complex Embeddings for Simple Link Prediction},
	author       = {Th{\'{e}}o Trouillon and others},
	year         = {2016},
	booktitle    = {The 33nd Int. Conf. on Machine Learning, {ICML}}
}

@inproceedings{WangWGD18,
	title        = {Improving Knowledge Graph Embedding Using Simple Constraints},
	author       = {Boyang Ding and others},
	year         = {2018},
	booktitle    = {The 56th Annual Meeting of the Association for Computational Linguistics, {ACL}},
}

@inproceedings{WangZFC14,
	title        = {Knowledge Graph Embedding by Translating on Hyperplanes},
	author       = {Zhen Wang and others},
	year         = {2014},
	booktitle    = {The 28th {AAAI} Conf. on Artificial Intelligence},
}

@inproceedings{XiongHW17,
	title        = {DeepPath: {A} Reinforcement Learning Method for Knowledge Graph Reasoning},
	author       = {Wenhan Xiong and Thien Hoang and William Yang Wang},
	year         = {2017},
	booktitle    = {The Conf. on Empirical Methods in Natural Language Processing, {EMNLP}},
}

@inproceedings{YangYHGD14a,
	title        = {Embedding Entities and Relations for Learning and Inference in Knowledge Bases},
	author       = {Bishan Yang and others},
	year         = {2015},
	booktitle    = {3rd Int. Conf. on Learning Representations}
}

@inproceedings{ZhangCZW20,
  author       = {Zhanqiu Zhang and others},
  title        = {Learning Hierarchy-Aware Knowledge Graph Embeddings for Link Prediction},
  booktitle    = {The 34th {AAAI} Conf. on Artificial Intelligence},
  year         = {2020},
}

@article{VriesT25,
  author       = {Sjoerd de Vries and
                  Dirk Thierens},
  title        = {Learning with confidence: training better classifiers from soft labels},
  journal      = {Mach. Learn.},
  volume       = {114},
  number       = {11},
  year         = {2025},
}

@String{Computing = "Computing" }

@ArtifactSoftware{R,
    title = {R: A Language and Environment for Statistical Computing},
    author = {{R Core Team}},
    organization = {R Foundation for Statistical Computing},
    address = {Vienna, Austria},
    year = {2019},
    url = {https://www.R-project.org/},
}

\end{document}